\documentclass[letterpaper, 10 pt, conference]{ieeeconf}%

\usepackage[utf8]{inputenc}%
\usepackage[T1]{fontenc}%
\usepackage{hyperref}%
\usepackage{url}%
\usepackage{placeins}
\usepackage{pifont}
\usepackage{graphicx}
\usepackage{times}
\usepackage{amsmath}
\usepackage{mathrsfs}
\usepackage{amssymb}
\usepackage{colortbl}
\usepackage{xcolor}
\usepackage{bm}
\usepackage{balance}
\usepackage{algorithm}
\usepackage{algorithmic}
\usepackage{booktabs}
\usepackage{rotating}
\usepackage{multirow}
\usepackage{comment}
\usepackage{amsfonts}%
\usepackage{nicefrac}%
\usepackage{microtype}%
\usepackage{lipsum}
\usepackage[font=small]{caption}
\usepackage[font=footnotesize]{subfig}
\def\Hline{
\noalign{\ifnum0=`}\fi\hrule \@height 4.\arrayrulewidth \futurelet
\reserved@a\@xhline}

\IEEEoverridecommandlockouts%

\title{\LARGE \bf
Force-Aware Keypoint Policies:\\ Visuo-Tactile Generalization for Tool-Use
}

\author{Yuka Ariki$^{\dag}$, Tetsuya Narita$^{\dag}$\\}

\begin{document}
\maketitle
\footnotetext[1]{$^{\dag}$ Sony Group Corporation, Japan.\\
yayukaar@gmail.com, Tetsuya.A.Narita@sony.com}
\thispagestyle{empty}
\pagestyle{empty}
\setlength\floatsep{4pt}
\setlength\textfloatsep{8pt}
\setlength\intextsep{3pt}
\setlength\abovecaptionskip{3pt}
\begin{abstract}

Generalizing robotic tool-use skills across different tools remains challenging, since differences in geometry and compliance change the force needed for successful manipulation. Existing imitation learning methods perform well on a specific tool, but even small changes in tong shape, mass, or stiffness often require collecting new training data. In this paper, we propose Force-Aware Keypoint Policies (FAKP), a visuo-tactile framework for tong manipulation. Our method represents tongs and tweezers using a small set of visual keypoints and fuses them with tactile signals through cross-attention to anticipate the tactile force that the tool will transmit during manipulation. This anticipated force conditions a transformer-based policy that generates low-level actions for grasping and placing. 
Experiments on a real robot with six tongs (three held out) show that FAKP achieves higher success rates than image-only and image+tactile variants of the same policy, with the largest gains in zero-shot transfer to unseen tongs and to pick positions outside the training distribution. Two existing baselines trained on the same demonstrations rarely completed the task in the unseen settings.
\end{abstract}

\section{Introduction}
\label{sec:introduction}
Tool use is crucial for enabling robots to perform practical tasks in real-world environments. Among various tools, tongs are particularly useful because of their simplicity and broad applicability to grasping, transferring, and placing objects. However, variations in tong geometry and compliance directly affect the force required for successful manipulation, making generalization difficult. Recent learning-based methods, such as Diffusion Policy (DP)~\cite{chi2023diffusionpolicy} and Action Chunking Transformer (ACT)~\cite{ACT2023}, achieve strong performance in robotic manipulation, but they remain sensitive to changes in grasp force, object properties, and object position in tong-based tasks. As a result, they often require closely matched training and deployment conditions, limiting their applicability in dynamic environments. In this paper we address how a robot can acquire a tong-use skill from a small number of demonstrations and transfer it to tongs it has never held, by anticipating the force the new tool will transmit rather than by memorizing tool-specific motions.
\begin{figure}[t]
\centering
\includegraphics[width=0.65\linewidth]{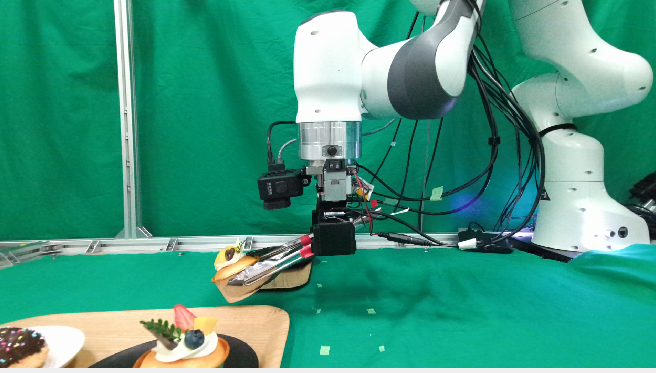}
    \caption{Environment involving tong-based object manipulation}
    \label{fig:ponti}
\end{figure}

Several prior works have explored generalizable tool-use
and manipulation policies. FUNCTO~\cite{functo2025} introduces a
function-centric framework for one-shot imitation of tool
manipulation, while DITTO~\cite{ditto2024} learns trajectory transformations for adapting demonstrations and ORION~\cite{orion2024}
leverages object graphs from human videos for manipulation.
These methods highlight the value of transferable policies,
but they do not explicitly address tool-specific force requirements arising from differences in compliance or grasping characteristics. Keypoint-based representations have also
emerged as effective abstractions for generalization. Keypoint
Action Tokens~\cite{keypointtokens2024}, ReKep~\cite{ReKep2024}, and P3-PO~\cite{p3po2024}
show how manipulation-relevant points and relational constraints can support spatial and visuo-spatial generalization.
Similarly, DINOBot~\cite{dinobot2024}, moka~\cite{moka2024}, and SKIL~\cite{SKIL2026}
demonstrate the benefit of visual prompting and foundation-model-based representations for open-world manipulation.
However, these approaches mainly focus on geometry and
spatial reasoning, without modeling force-related tactile
information.

Tactile sensing has recently been incorporated into robotic
policy learning to go beyond vision-only manipulation.
Several methods~\cite{Okada2024,Tacdif2024,George2024VITaLPV,huang2024dvitac} integrate tactile contact information into diffusion models and ACT-like policies to enforce physical constraints, while a tactile extension of P3-PO~\cite{p3po2024} and Feel the Force~\cite{feelforce2025} emphasize the importance of explicitly modeling force information from human demonstrations.
Our approach is closely related to prior visuo-tactile policy learning methods~\cite{TouchWild2025,heng2025vitacformer}; it extends them by introducing a keypoint-based abstraction of tool geometry. 
In this way, our method jointly addresses
both structural variation across tools and the force estimation
needed for stable manipulation.
\begin{itemize}
    \item The proposed method anticipates tool-specific tactile forces from visual keypoints and tactile signals, and conditions action prediction on this estimate, which improves robustness to variations in geometry and compliance.
    \item The framework enables grasping and placing with previously unseen tongs without additional training data, from 55 demonstrations in total.
    \item Its applicability beyond tongs is illustrated with tweezers (quantitatively) and a multi-fingered hand (qualitatively).
   
\end{itemize}
Experiments on a real robotic platform show that our method achieves higher success rates than image-only and image+tactile variants, particularly for unseen tongs and extrapolated pick positions. The number of trials per condition is small, so we treat the differences as trends and discuss the limitations of the evidence in Section~\ref{subsec:limitations}.

\section{Proposed framework}%
\begin{figure}[t]
    \centering
    \includegraphics[width=\linewidth]{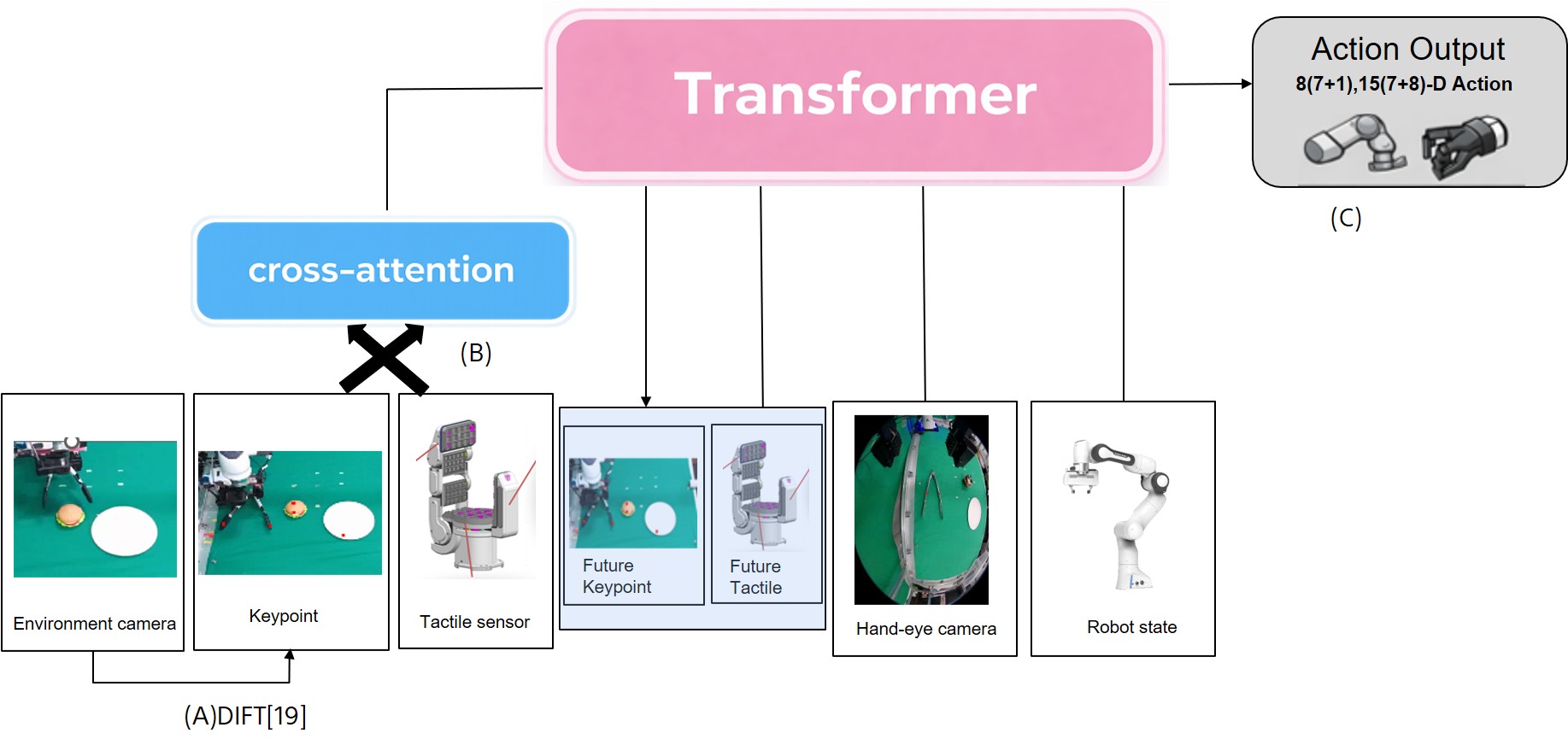}
    \caption{Overview of the proposed framework, Force-Aware Keypoint Policies. 
    (A) Visual observations are processed into a keypoint-based tool representation; (B) keypoints and tactile history are fused by cross-attention to predict the keypoint features and tactile forces over the next $H_p$ steps; (C) the predicted features condition a transformer policy that outputs action chunks for grasping the tool, picking the object, and placing it, enabling generalization across different tongs.}
    \label{fig:method_overview}
\end{figure}

\label{sec:framework}
Our goal is to enable a robot to generalize tool-use skills across different tongs by leveraging a multimodal representation that combines visual keypoints and tactile feedback. Figure~\ref{fig:method_overview} illustrates the overall architecture of our proposed framework, ``Force-Aware Keypoint Policies'', which consists of three main components: (A) keypoint-based tool representation, (B) multimodal visuo-tactile fusion with force estimation, and (C) action prediction via a transformer-based policy.
\subsection{Extraction force aware keypoint }%
\label{sec:keypoint}
A key challenge in generalizing tool manipulation is the variation in geometry across different tongs. 
While some tongs are short and rigid, others are long and compliant, and these differences strongly influence how the robot must grasp and apply force. 
\begin{figure}[t]
    \centering
    \includegraphics[width=\linewidth]{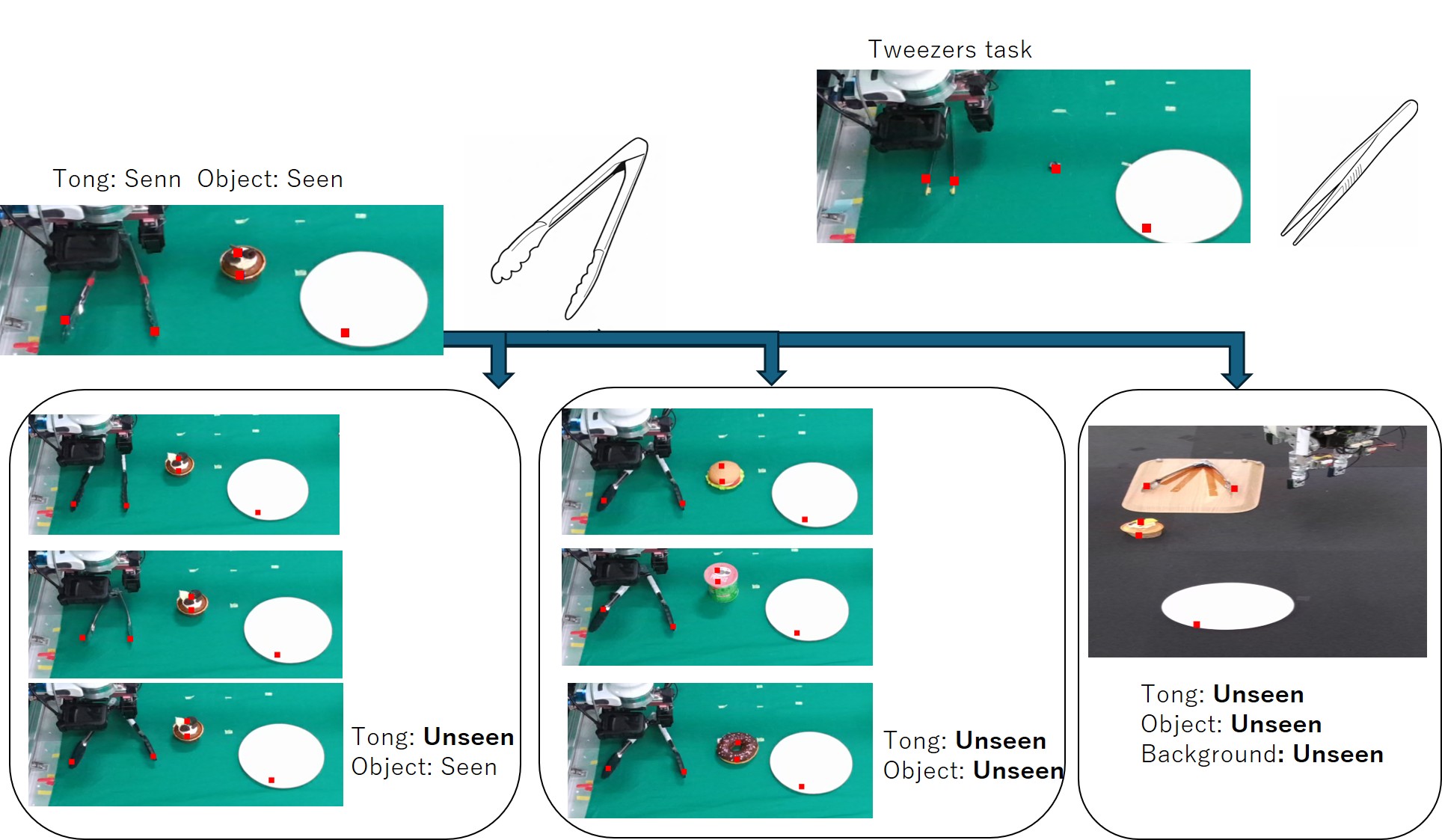}
    \caption{One-shot correspondence transfer within the keypoint-based framework: the five reference keypoints (two tong tips, two object points, one plate point) annotated on a single reference image are transferred to unseen tongs, objects, and backgrounds.}
    \label{fig:ourkeypoint}
\end{figure}
Specifically, given an RGB observation of the tong in the scene, we employ the diffusion-feature correspondence of DIFT~\cite{tang2023emergent} to locate a small number of semantically meaningful points, such as the tong tips. The $K=5$ keypoints (two tong tips, two points on the object, and one point on the plate) are annotated manually on a single reference image, following P3-PO~\cite{p3po2024}, and DIFT transfers them to new scenes (Fig.~\ref{fig:ourkeypoint}).

Formally, let $I_v$ denote the visual input and $f_{kp}(\cdot)$ the keypoint extraction function. 
We obtain a set of $K$ keypoints as $\mathcal{K} = f_{kp}(I_v) = \{k_1, k_2, \ldots, k_K\}$, $k_i \in \mathbb{R}^2$, in the image of a fixed top camera.
While DIFT provides flexible and robust correspondence, it is computationally expensive (several seconds per image). Therefore, following previous works~\cite{keypointtokens2024,ReKep2024,p3po2024}, we use DIFT-generated annotations on the demonstration images to train a light-weight heatmap detector (a small U-Net with one output channel per keypoint, trained with a weighted binary cross-entropy against Gaussian targets), which runs at the control rate. At deployment, DIFT is run once on the first frame to initialize the keypoints and the U-Net tracks them in every subsequent frame; a keypoint whose heatmap peak falls below a confidence threshold is held at its last position.
Finally, $\mathcal{K}$ is mapped to the table plane through a homography and converted into a translation-invariant relative representation: the vector from the tip midpoint to the object centre, the vector from the object centre to the plate point, their lengths and unit directions, and the object diameter vector, giving a 13-dimensional feature per frame. The policy receives the last $H_h$ frames of this feature ($H_h=18$, i.e.\ 1.8\,s at 10\,Hz).

\subsection{Visuo-Tactile Fusion and Force Estimation }%
\label{sec:visuo}

While keypoints capture the structural geometry of the tong, they do not encode how much force is required to successfully manipulate an object. 
This is particularly important for tongs with different stiffness or compliance, where the same grasp configuration can lead to failure without appropriate force modulation. 
To address this challenge, we integrate tactile sensing with the keypoint-based representation to estimate tool-specific force requirements.

At each timestep, the robot receives the tactile input $s^{tac}$ from the sensors mounted on the gripper fingertips, along with the visual keypoint features $\mathcal{K}_{tong}$; both are given as histories of the last $H_h$ frames. 
We embed both modalities into a shared feature space: 
\begin{equation}
z_v = f_v(\mathcal{K}_{tong}), \quad z_f = f_f(s^{tac}),
\end{equation}
where $f_v(\cdot)$ is a keypoint encoder and $f_f(\cdot)$ is a tactile encoder. The fused representation is obtained by cross-attention, $z_{vf} = \mathrm{CrossAttn}(z_v, z_f)$, which allows tactile signals to be interpreted in the geometric context of the tong keypoints. From $z_{vf}$ two prediction heads output the anticipated keypoint features $\hat{z}_v$ and tactile forces $\hat{z}_f$ for the next $H_p=18$ steps. This module learns to generalize across different tongs by mapping tactile patterns and geometric context to the forces that a given tool transmits while grasping.
During training, we supervise the prediction heads with the keypoint features and tactile forces actually recorded in the following $H_p$ steps of the demonstration. The objective is to minimize the prediction error:
\begin{equation}
\mathcal{L}_{\mathcal{K}} = \| \hat{z}_v - z_{v}^{gt} \|_2^2,
\end{equation}
\begin{equation}
\mathcal{L}_{force} = \| \hat{z}_f - z_f^{gt} \|_2^2,
\end{equation}
where $z^{gt}_v \in \mathbb{R}^{H_p \times 13}$ and $z^{gt}_f \in \mathbb{R}^{H_p \times d_f}$ are the recorded keypoint features and tactile features over the prediction horizon ($d_f$ is the tactile feature dimension, Section~\ref{subsec:hardware}). The targets thus cover the current state and its short-term future.

By explicitly modeling the interaction between geometry and contact, this visuo-tactile fusion enables the policy to infer the physical requirements of novel tongs, which is a critical step toward generalizable tool-use.
\subsection{Action Prediction via Transformer}
\label{subsec:policy}
Once the anticipated features $\hat{z}_v, \hat{z}_f$ have been estimated through visuo-tactile fusion, the final step is to generate low-level actions that enable the robot to execute grasping and placing with the given tong. 
Our method is based on the Action Chunking Transformer (ACT) framework~\cite{ACT2023}, which has demonstrated strong performance in learning long-horizon robotic manipulation tasks by segmenting action sequences into manageable chunks. The hand-eye image, the proprioceptive state, the keypoint and tactile histories, and the predicted $\hat{z}_v, \hat{z}_f$ are all tokens of the transformer encoder; the decoder queries produce the action chunk.

The ACT model is trained to minimize the error between generated and demonstrated action sequences. 
Given a ground-truth sequence of actions $a_{1:T}$ and chunks $c_t = \{a_t, a_{t+1}, \ldots, a_{t+H-1}\}$ with $H=100$, the training loss is the standard ACT objective, an $\ell_1$ reconstruction term plus the KL regularization of the CVAE latent:
\[
\mathcal{L}_{ACT} = \sum_{t} \| c_t - \hat{c}_t \|_1 + \beta\, \mathrm{KL}\big(q(z \mid c_t, s_t)\,\|\,\mathcal{N}(0, I)\big),
\]
where $\hat{c}_t$ is the predicted action chunk and $\beta$ is the KL weight. 
By integrating $\hat{z}_{v},\hat{z}_f$ into the conditioning input, the model learns to generate force-aware action sequences that adapt to tool-specific requirements.
The final loss is expressed as follows:
\begin{equation}
\mathcal{L}=\mathcal{L}_{ACT}+w_1\mathcal{L}_{force}+w_2\mathcal{L}_{\mathcal{K}}
\end{equation}
$w_1, w_2$ are weighting parameters. 
This supervision encourages the network to learn visuo-tactile correspondences that reflect tool compliance and object interaction properties. All policies are trained from the same 55 demonstrations with the same chunk size, number of training steps, and optimizer settings; a single training seed is used.

\begin{table}[ht]
\centering
\caption{Characteristics of the tong variants used in the experiments. 
Three tongs are used for training and three for zero-shot evaluation. ``Closing force'' is the force measured with a force gauge when the tong is fully closed, i.e.\ a stiffness proxy (larger = stiffer). Test 3 lies outside the training range; Test 1 and Test 2 lie within it.}
\label{tab:tong_properties}
\resizebox{0.8\linewidth}{!}{%
\begin{tabular}{lcccc}
\toprule
Tong ID & Length (m) & Open width (m) & Closing force (kgf) & Weight (kg)\\
\midrule
Train 1 & 0.235 & 0.115 & 0.32 & 0.04\\
Train 2 & 0.31 & 0.13& 0.35  & 0.065\\
Train 3 & 0.21 & 0.16 & 0.9  & 0.13\\
Test 1  & 0.29 & 0.12 & 0.69 & 0.06 \\
Test 2  & 0.17 & 0.09 & 0.35 & 0.02\\
Test 3  & 0.22 & 0.14 & 1.5 & 0.086\\
\bottomrule
\end{tabular}%
}
\end{table}

\begin{figure}[ht]
\begin{center}
     \includegraphics[ width=\linewidth]{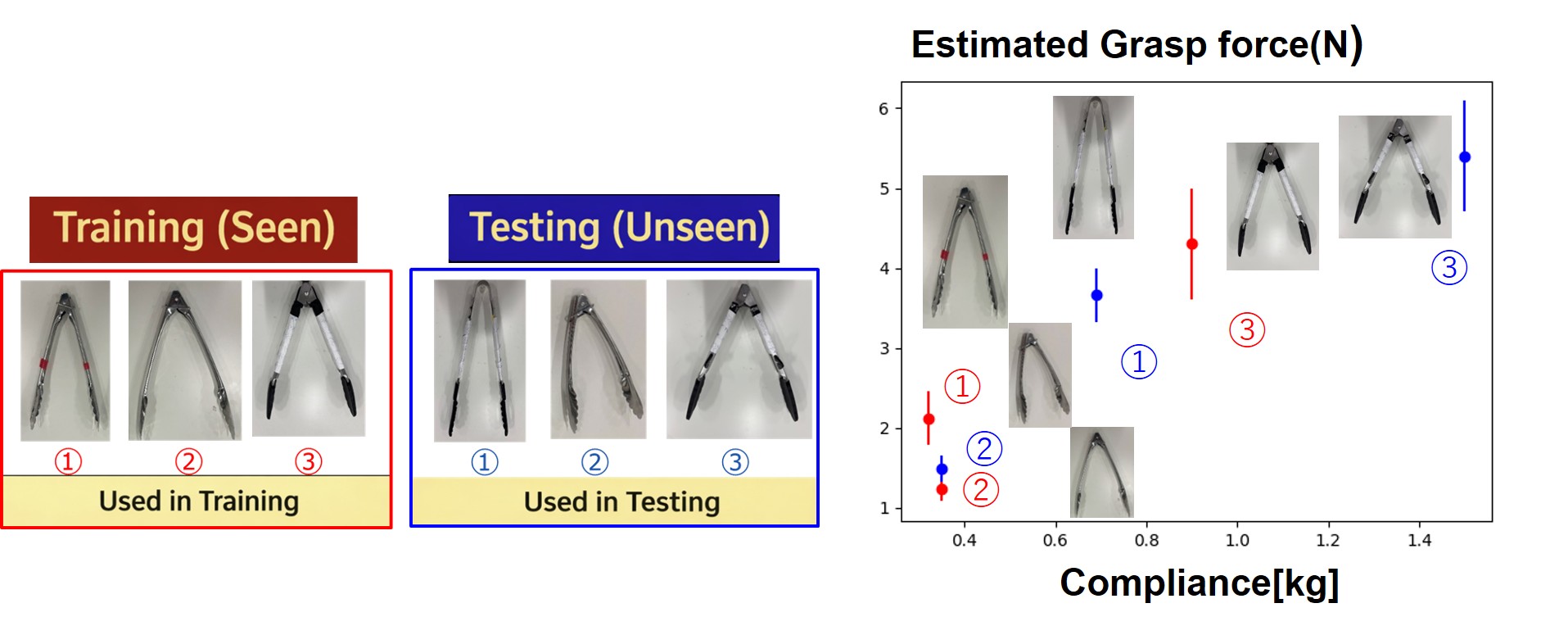}
\caption{Left:Tong variations used in the experiments.
The three training tongs are enclosed in red boxes, and the three test tongs are enclosed in blue boxes.  Right: measured closing force vs.\ anticipated tactile force.
The x-axis shows the closing force of each tong measured by a force gauge (Table~\ref{tab:tong_properties}), and the y-axis shows the anticipated grasp force $\hat{z}_f$ at a single seen pick-and-place position, averaged over five trials (bars: variation over these trials). The anticipated force increases with the measured closing force. In the plot the two axes are labelled ``Compliance'' and ``Estimated grasp force''.}
\label{fig:tongval}
\end{center}
\end{figure}
\begin{figure}[htbp]
\begin{center}\includegraphics[width=0.85\linewidth]{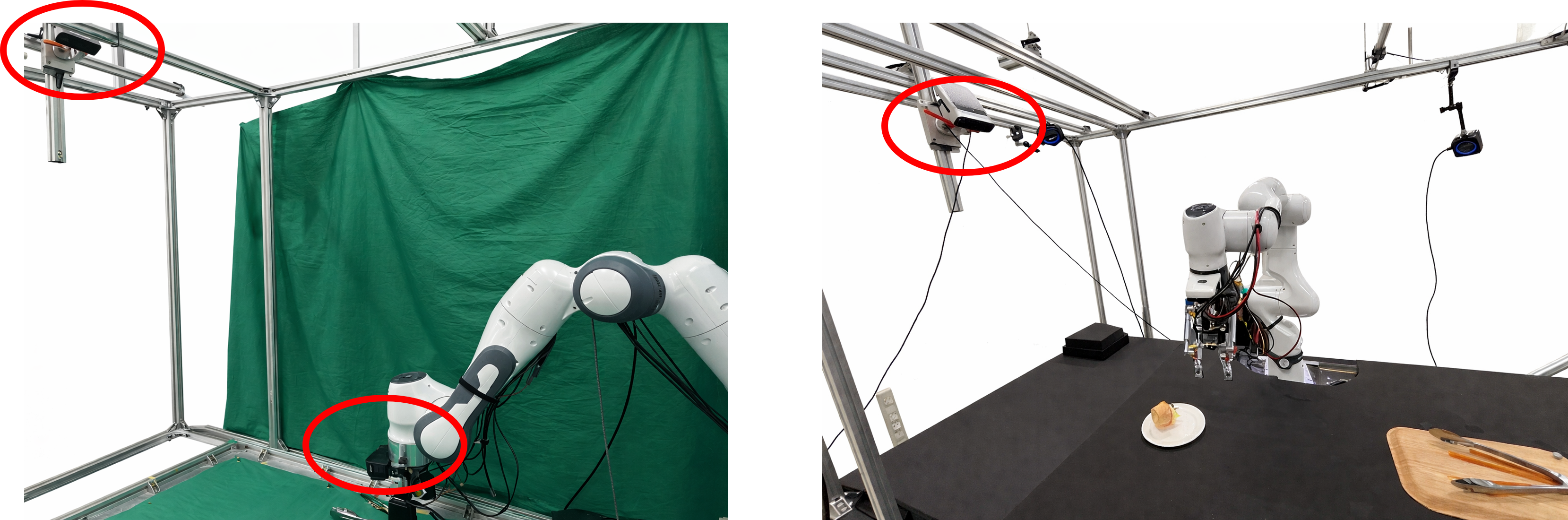}
\caption{Camera setup used in our experiments (gripper and multi-finger hand). A fixed top camera (Azure Kinect, RGB only) is used to extract the keypoints, while a wrist-mounted fisheye camera (GoPro, as in UMI~\cite{chi2024universal}) provides the image input of the policy in the gripper setting.}
\label{fig:sim_setup}
\end{center}
\end{figure}

\begin{figure}[ht]
\vspace{-8pt}
\begin{center}
     \includegraphics[clip, width=0.5\linewidth]{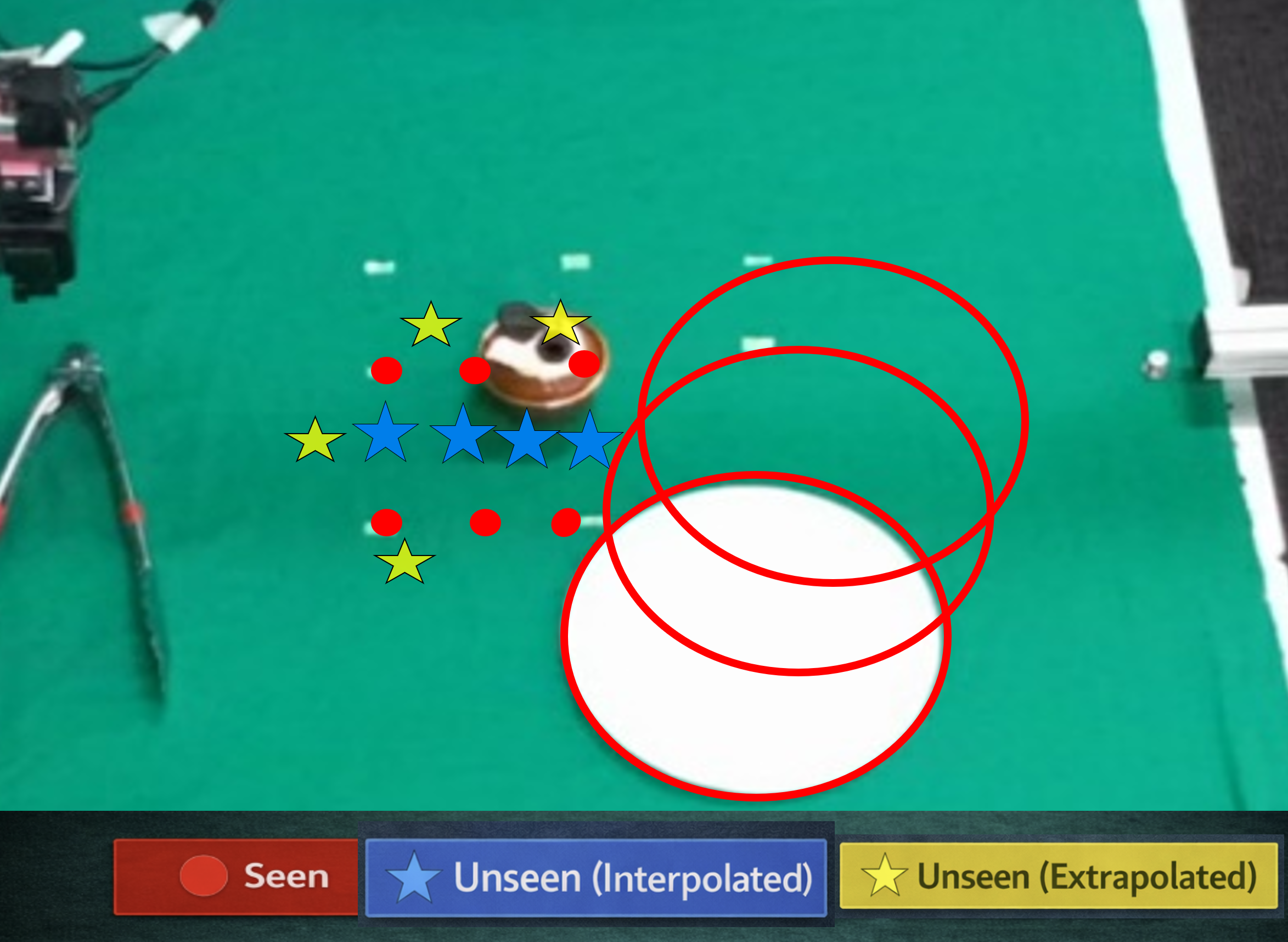}
\caption{Variations of pick and place positions for seen and unseen settings. Unseen pick positions are further divided into interpolated and extrapolated settings.}
\label{fig:posval}
\end{center}
\end{figure}

\begin{figure}[htbp]
\begin{center}
     \includegraphics[ width=0.5\linewidth]{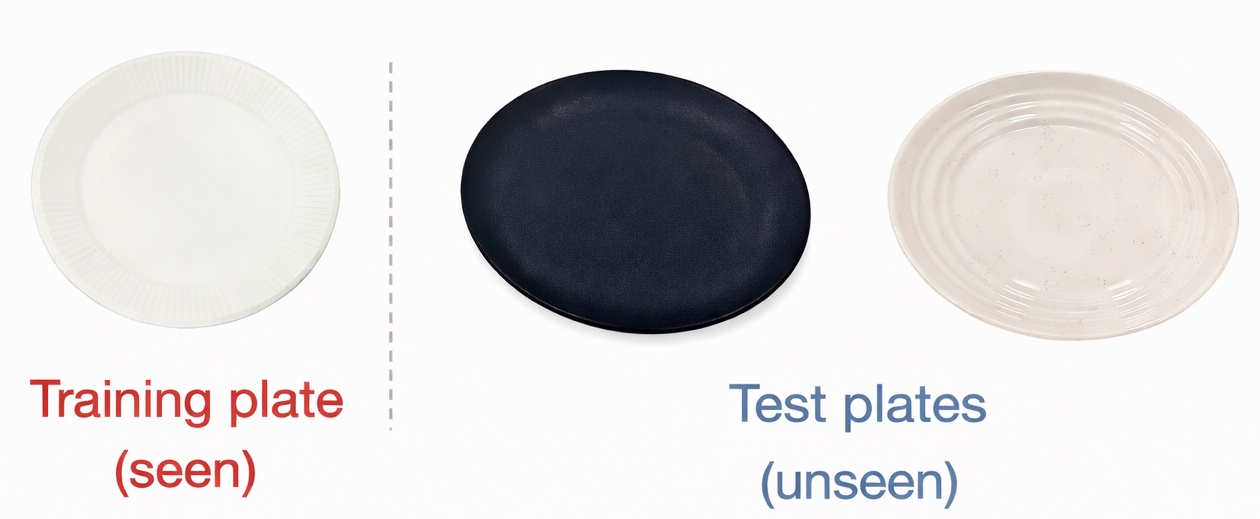}
\caption{The variations of plates. The ones used for training are highlighted with red.}
\label{fig:plateval}
\end{center}
\end{figure}
\begin{figure}[ht]
\begin{center}
     \includegraphics[ width=\linewidth]{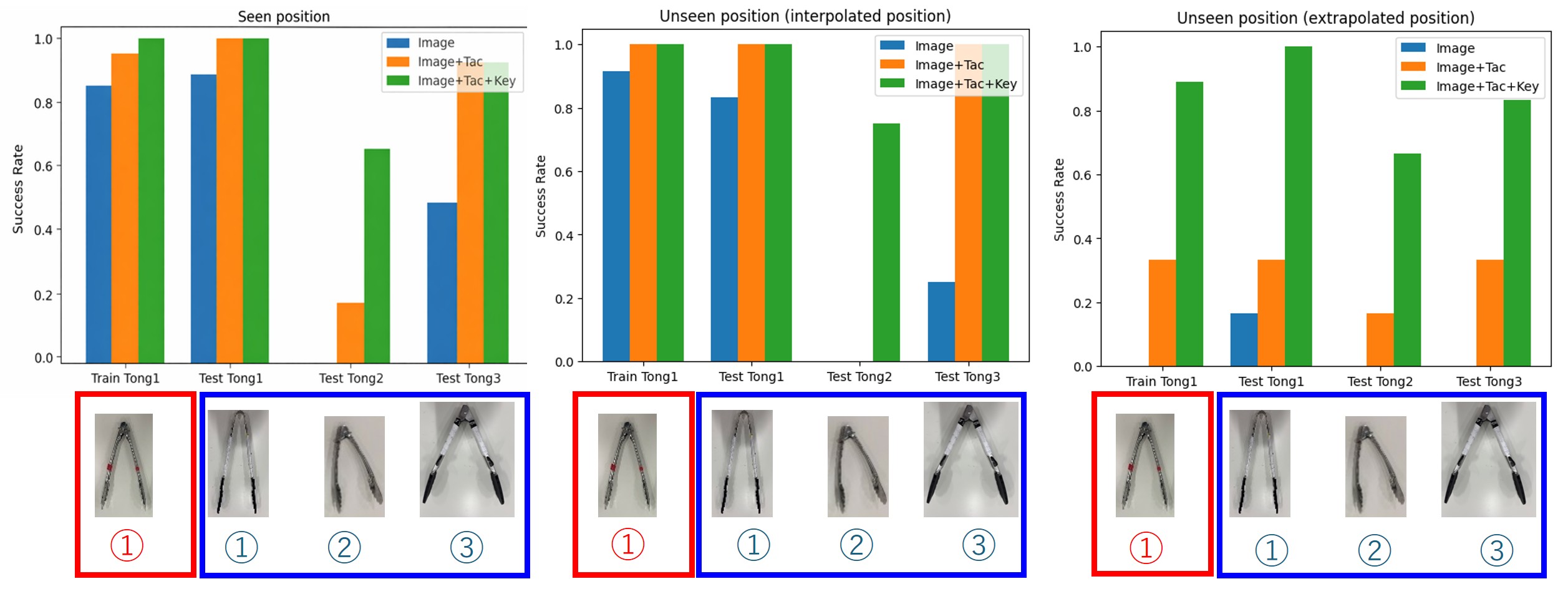}
\caption{Comparison of results using the training tong (Train1) and three unseen test tongs (Test 1–3) in Fig.~\ref{fig:tongval}.
Success rates are reported for pick positions under three settings: seen, unseen (interpolated), and unseen (extrapolated) in Fig.~\ref{fig:posval}. Each bar represents a different input modality: image-only, image + tactile, and image + tactile + keypoint (ours).}
\label{fig:genepicktong}
\end{center}
\end{figure}

\section{Experiments}
\label{sec:experiment}
We evaluate the proposed framework in real-robot experiments involving picking and placing with multiple types of tongs. The experiments are designed to test the framework's ability to generalize to previously unseen tongs, pick positions, plates, and objects. Figure~\ref{fig:posval} shows the variations of pick and place positions for the seen and unseen settings; unseen pick positions are further divided into interpolated and extrapolated settings. Figure~\ref{fig:plateval} shows the variations of the plate, and Fig.~\ref{fig:objval} the objects of different weight picked with the tongs.
\subsection{Hardware setup}
\label{subsec:hardware}
The robot is a 7-DoF arm with a 1-DoF parallel gripper (8 DoF in total); the policy outputs the Cartesian end-effector pose and the gripper command at 10\,Hz. An Azure Kinect mounted above the table (``top view'' in Fig.~\ref{fig:sim_setup}) provides the RGB image from which the keypoints are extracted; its depth channel is not used. Following the Universal Manipulation Interface~\cite{chi2024universal}, a GoPro fisheye camera is mounted on the wrist and its image is the visual input of the policy.
Inside each fingertip, we attach tactile sensors~\cite{NariTactile2020} with 4 by 4 elastic hemispheres placed on 12 by 12 pressure sensor nodes. The tactile sensors estimate the 3-axis force at each hemisphere by measuring its distortion. 
The three-axis forces of each fingertip are preprocessed, following the theory of translational and rotational slip~\cite{NariTactile2020}, into a compact tactile feature $s^{tac} \in \mathbb{R}^{d_f}$ built from the normal force, the shear force, and the translational and rotational slip components. This low-dimensional representation is more robust than the raw 144-node pressure maps to small changes in grasp location and to sensor noise.
\subsection{Dataset}
\label{subsec:dataset}
The robot is tasked with two primary manipulation tasks
Grasping and placing: securely lifting and transporting an object using tongs (and, in Section~\ref{subsec:multi}, tweezers).
Our goal is to accomplish a continuous sequence of tasks, including grasping the tool, grasping an object with the tool, transporting the object, placing the object onto a plate, and finally placing the tongs at a designated location.
We prepare a set of six tongs with different geometries and compliance levels, including short rigid tongs, long flexible tongs, and wide-tip tongs. 
The variations of the tongs used for training and testing are summarized in Table~\ref{tab:tong_properties}. Figure~\ref{fig:tongval} shows the variations of the tongs.
This diversity introduces significant variation in the force required for successful manipulation.
Among the six tongs, three are used for training, while the remaining three are held out for zero-shot evaluation. 
This setup allows us to rigorously test the ability of each method to generalize to tools with unseen geometries and compliance.
Using a SpaceMouse, we collected training data with the three training tongs by picking a single object at the pick and place positions indicated by the red points in Fig.~\ref{fig:posval}, i.e.\ 18 trajectories per tong (54 in total). In addition, we included one demonstration trajectory for a different object. In total, we prepared 55 trajectories as training data; the same 55 trajectories are used for every policy variant and baseline.
\subsection{Evaluation Metrics}
\label{subsec:evmet}
We evaluate the performance of our method on a long-horizon tool-use task consisting of a continuous sequence of actions: grasping the tool, grasping an object using the tool, transporting the object, placing the object onto a plate, and finally placing the tongs at a designated location.

\subsubsection{Tong and Pick Position Generalization.}
We evaluate generalization performance based on the correspondence between pick and place positions. Pick positions are evaluated separately for training data (seen) and test data (unseen). Furthermore, unseen settings are divided into two categories: interpolated and extrapolated. The extrapolated setting includes not only pick positions outside the training distribution but also cases where the relative positions of the plate and the object are swapped, resulting in two distinct pick positions (Figure.~\ref{fig:posval}).
We further evaluate the effect of different plate types in Fig.~\ref{fig:plateval}.

\subsubsection{Object Weight Generalization.}
We prepared a set of objects that can be reliably lifted and placed using the tongs. The weight of each object is reported in Fig.\ref{fig:objval}. The objects differ not only in weight but also in shape. 

A trial is counted as a success only if the whole sequence (grasp the tong, grasp the object, transport, place on the plate, return the tong) is completed. Success rates are computed from three trials per tong for each evaluated pick-and-place position and are reported for each tong and position setting; because the number of trials is small, small differences in success rate should not be over-interpreted.
\subsection{Baselines}
\label{subsec:baselined}
We compare three variants of our policy, which share the ACT backbone and training data and differ only in their inputs, and two external baselines:
\textit{Image}: ACT~\cite{ACT2023} with the wrist image and proprioception only.
\textit{Image+Tac}: the same policy with the tactile history and the tactile prediction head, but without keypoints.
\textit{Image+Tac+Key} (ours): the full framework with keypoints, tactile fusion, and both prediction heads.
The two external baselines are \textit{Diffusion Policy (DP)}~\cite{chi2023diffusionpolicy}, a vision-based policy trained on the same demonstrations, and \textit{Feel the Force (FTF)}~\cite{feelforce2025}, a keypoint-tracking-based visuo-tactile method.
The three variants isolate the contribution of tactile sensing and of the keypoint representation; the external baselines place the results in the context of existing methods.

\subsection{Extension to the Tweezers Task and Multi-Finger Hand}
\label{subsec:multi}
We examine the applicability of the proposed method to a tweezers task and to a multi-finger hand. 
Training data were collected via teleoperation: 18 demonstration trajectories for the tweezers task and 8 for the multi-finger hand. In the multi-finger setting no wrist camera is used, the hand action space is 8-DoF, and tactile sensors are attached to the index, middle, and thumb fingertips.

\vspace{-2pt}

\begin{figure}[ht]
\vspace{-8pt}
      \subfloat[Test pick position (Unseen Interpolated)]{\includegraphics[clip, width=\linewidth]{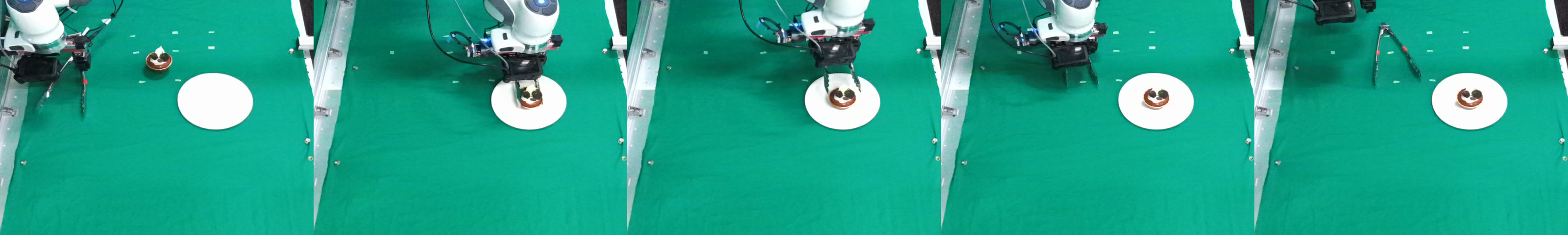}}
    \vspace{-8pt}
      \subfloat[Test pick position (Unseen Extrapolated)]{\includegraphics[clip, width=\linewidth]{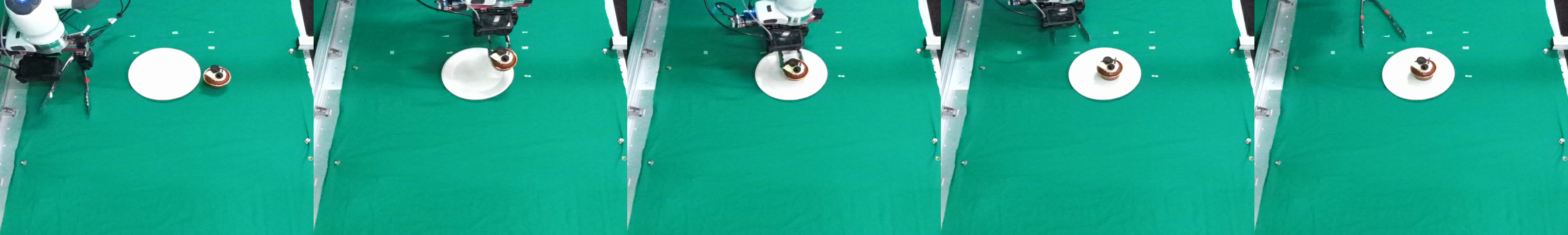}}
\caption{Result of pick position generalization}
\label{fig:resvalpos}
\end{figure}
\vspace{8pt}
\begin{figure}[ht]
\vspace{-8pt}
    \vspace{8pt}
      \subfloat[Test tong 1]{\includegraphics[clip, width=\linewidth]{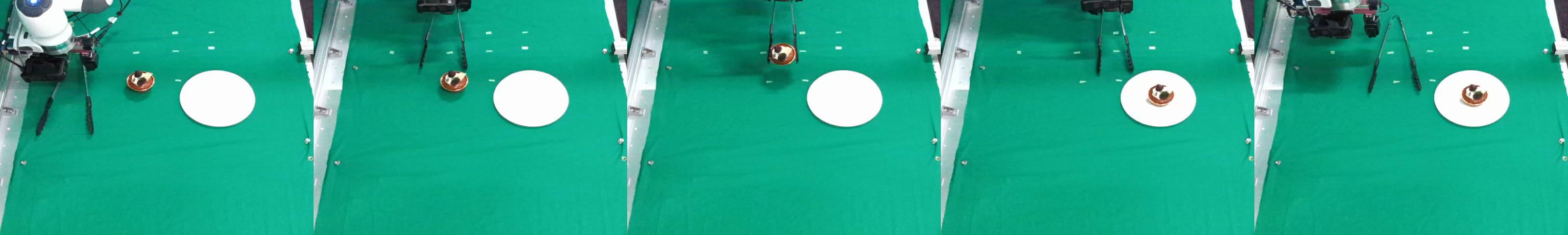}}
    \vspace{-8pt}
      \subfloat[Test tong 2]{\includegraphics[clip, width=\linewidth]{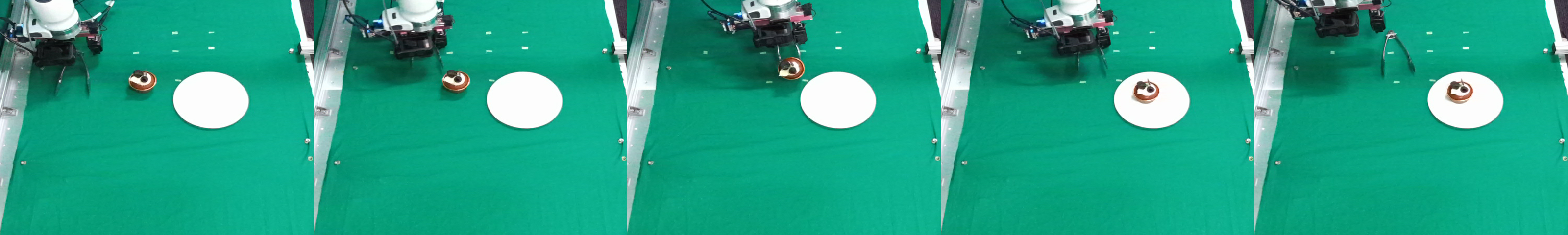}}
    \vspace{-8pt}
      \subfloat[Test tong 3]{\includegraphics[clip, width=\linewidth]{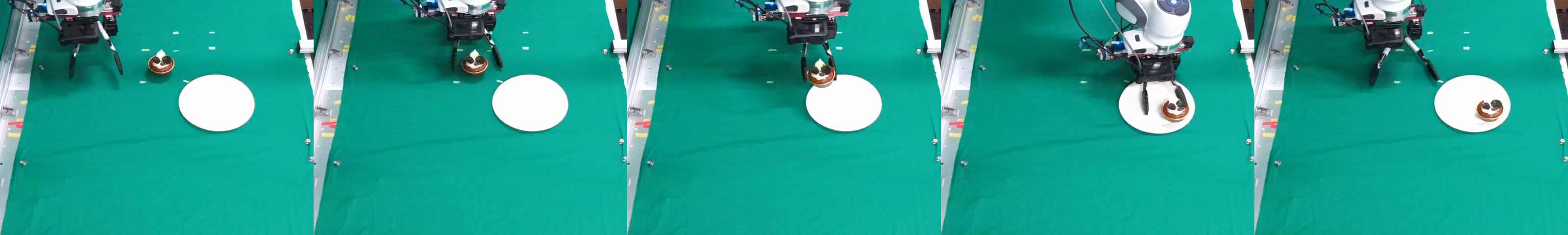}}
\caption{Zero-shot rollouts of our method with the three unseen test tongs.}
\label{fig:resvaltong}
\end{figure}
\begin{figure}[ht]
    \vspace{8pt}
     \subfloat[Plate B]{\includegraphics[clip, width=\linewidth]{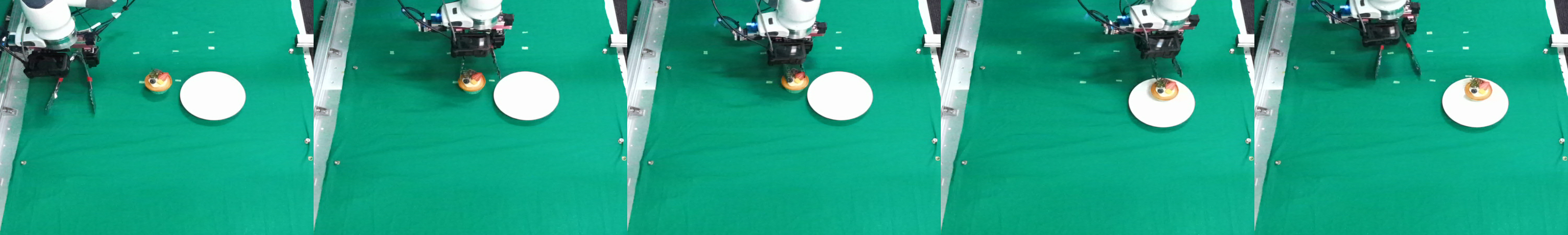}}
    \vspace{-8pt}
      \subfloat[Plate C]{\includegraphics[clip, width=\linewidth]{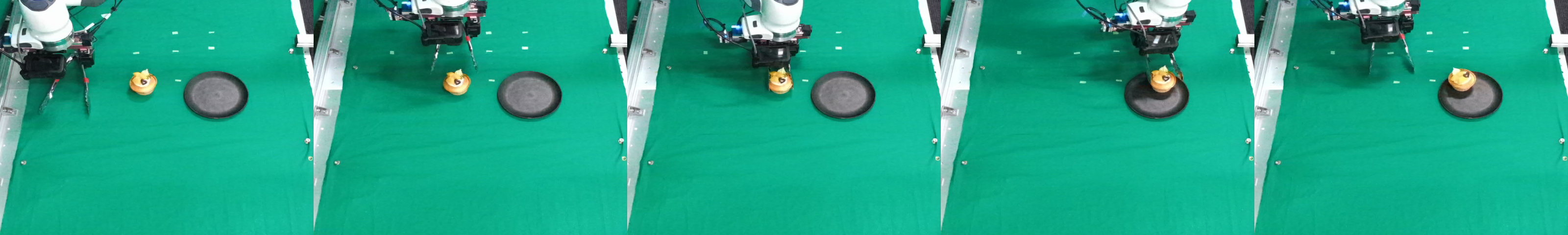}}
    \vspace{-8pt}   
\vspace{8pt}
\caption{Generalization performance under variations in plate type.}
\label{fig:resplateval}
\end{figure}

\begin{figure}[htbp]
\begin{center}
     \includegraphics[ width=\linewidth]{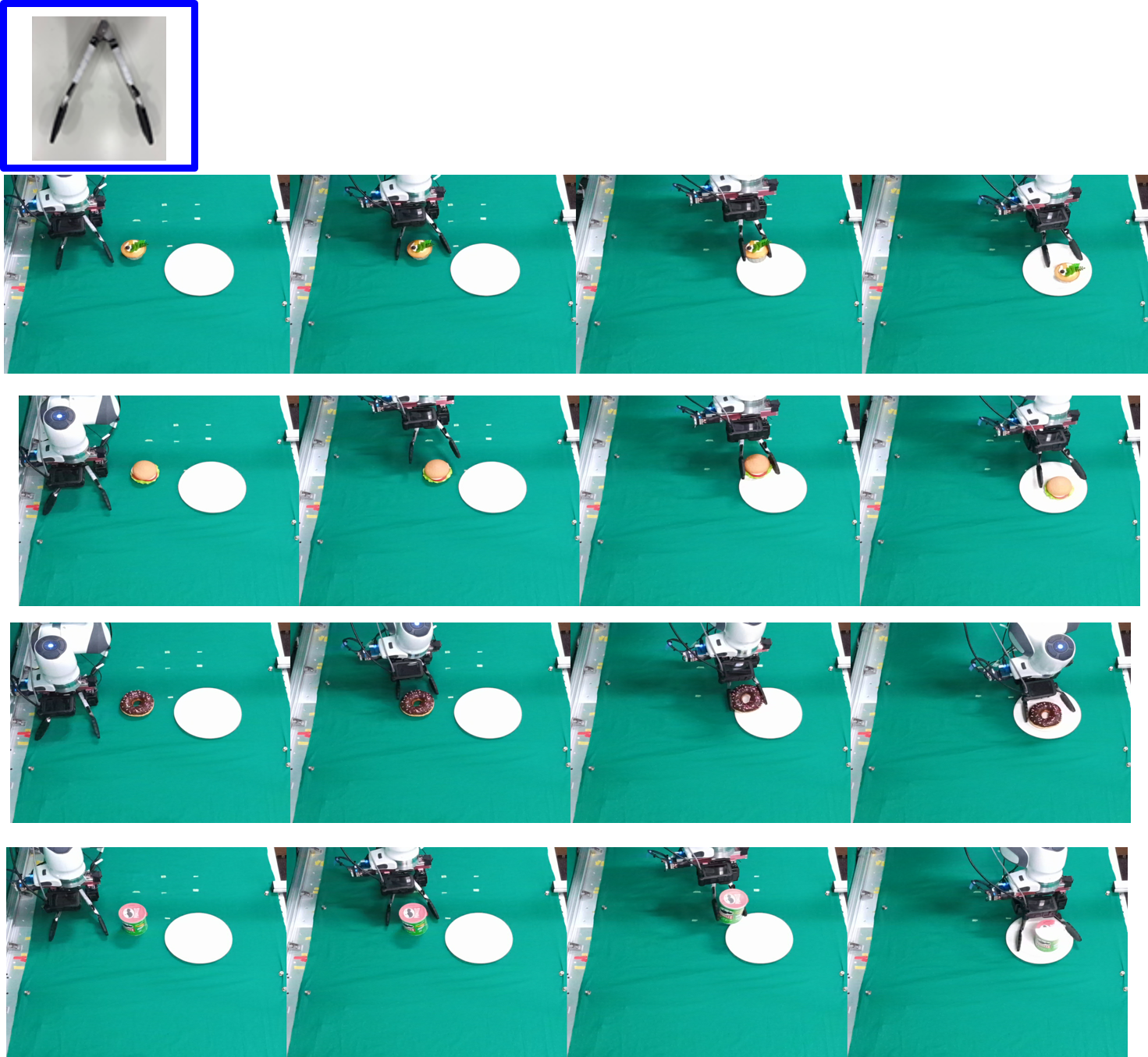}
\caption{Pick-and-place rollouts for unseen objects using the unseen Test Tong 3 (image+tactile+keypoint).}
\label{fig:geneobj}
\end{center}
\end{figure}
\begin{figure}[ht]
\begin{center}
     \includegraphics[ width=\linewidth]{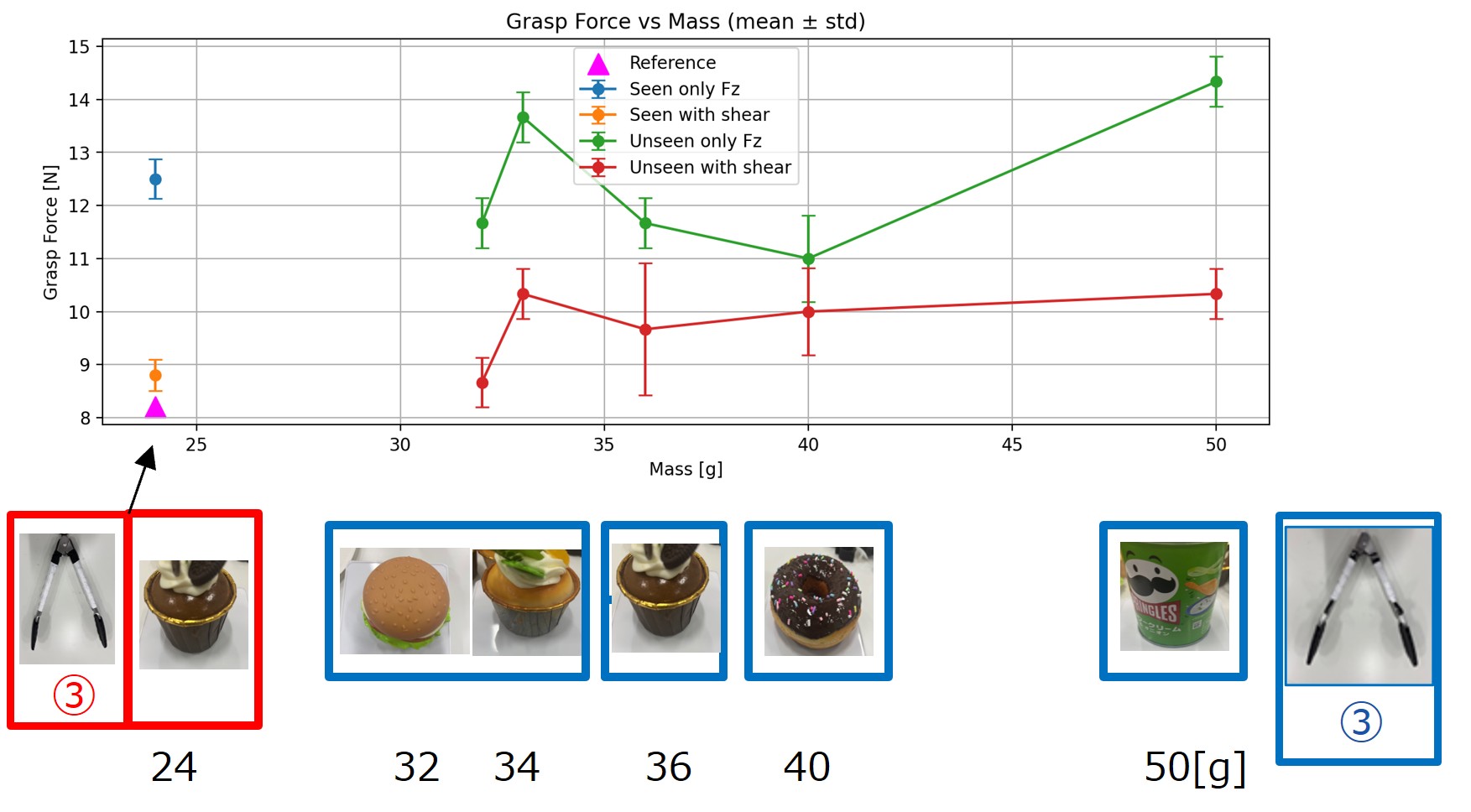}
\caption{Ablation of the tactile feature set: grasp force (mean $\pm$ std) applied when grasping objects of different mass with Test Tong 3 by two policies, one trained with the normal force only (``only $F_z$'') and one trained with normal force, shear, and slip (``with shear'', our default). ``Seen'' is the 24\,g training object, for which the reference force is also shown; ``Unseen'' are the heavier test objects. The policy trained with shear and slip stays close to the reference for the training object and applies less force than the force-only policy for every object.}
\label{fig:objval}
\end{center}
\end{figure}

\vspace{16pt}

\begin{figure}[ht]
\begin{center}
     \includegraphics[ width=0.5\linewidth]{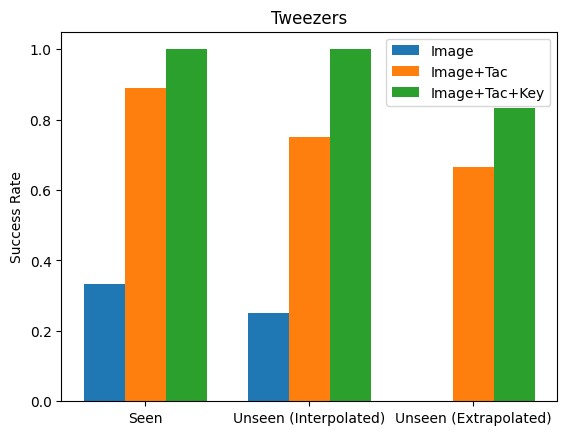}
\caption{Tweezers task: success rates for pick positions under the seen, unseen (interpolated), and unseen (extrapolated) settings of Fig.~\ref{fig:posval}. Each bar is an input modality: image-only, image + tactile, and image + tactile + keypoint (ours).}
\label{fig:pinres}
\end{center}
\end{figure}
\begin{figure}[ht]
     \subfloat[Tweezer task: Seen pick position]{\includegraphics[clip, width=\linewidth]{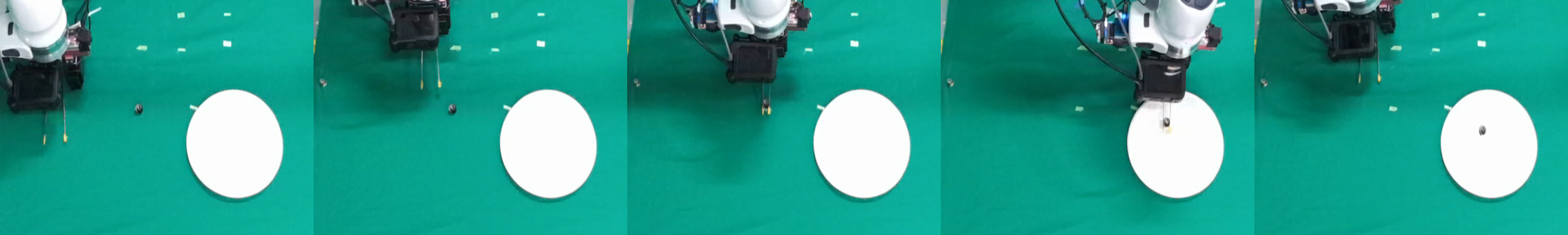}}
    \vspace{-8pt}
      \subfloat[Tweezer task: Unseen pick position]{\includegraphics[clip, width=\linewidth]{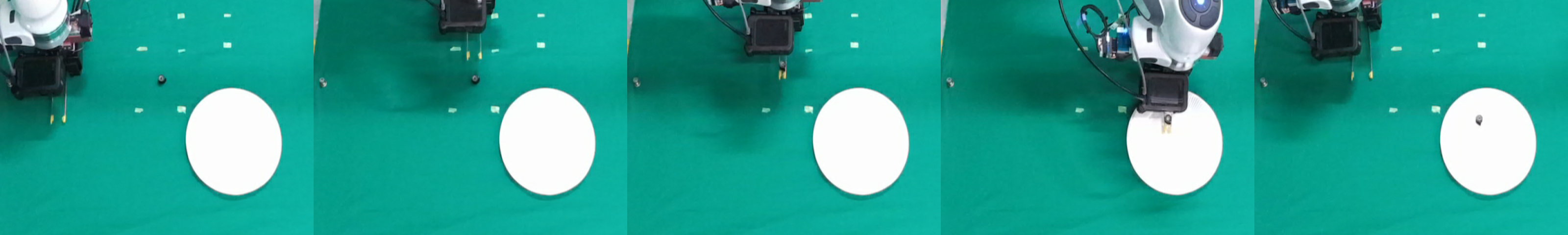}}
    \vspace{-8pt}   
\vspace{8pt}
\caption{Generated motion for the tweezers task.}
\label{fig:respinfig}
\end{figure}
\begin{figure}[ht]
\begin{center}
     \includegraphics[ width=\linewidth]{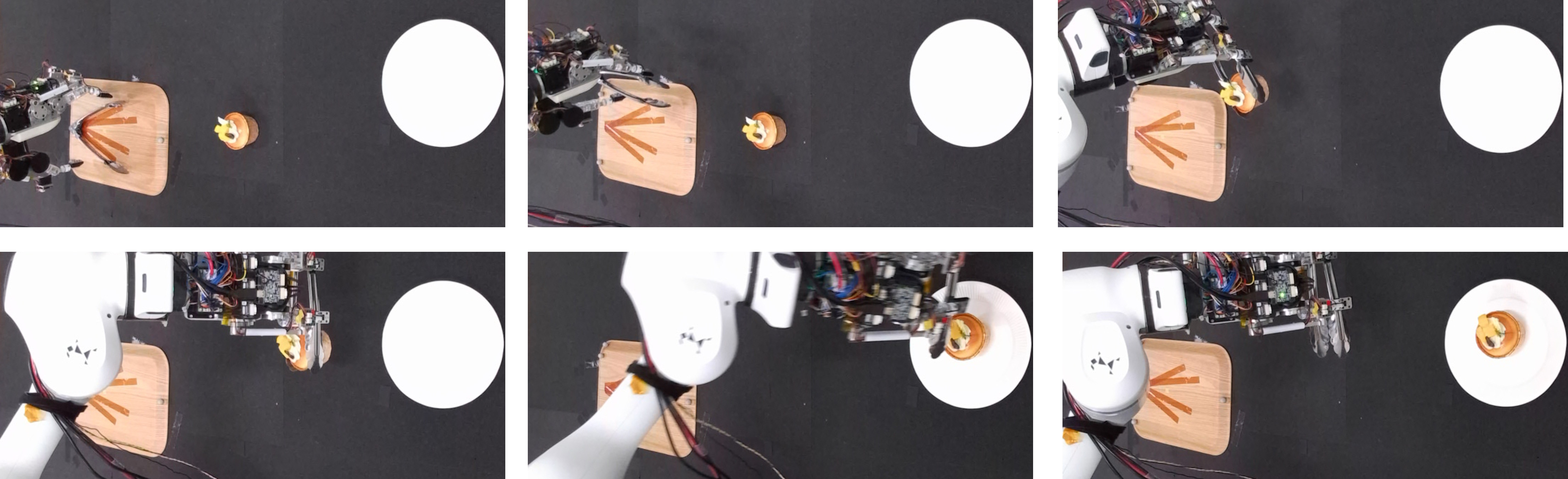}
\caption{Qualitative rollouts of our method with a multi-finger hand at an unseen pick position.}
\label{fig:multi}
\end{center}
\end{figure}

\vspace{-2pt}
\section{Results}
\label{sec:results}
\vspace{-1pt}

\subsection{Generalization across Tongs and Pick Positions}
\label{subsec:genepos}
As described in Section\ref{subsec:dataset}, three types of tongs were used for training while three tongs with distinct geometries and compliance were held out for zero-shot evaluation. 
Figure~\ref{fig:genepicktong} summarizes the quantitative performance across seen and unseen pick positions and tongs. 
Each subplot shows one of the three settings: seen, unseen (interpolated), and unseen (extrapolated); within each, results are reported for the training tong and for the three unseen test tongs, and each bar is an input modality: image-only, image + tactile, and image + tactile + keypoint (ours).
With the training tong and seen or interpolated positions, the image-only policy already succeeds in most trials, so there is little room for improvement. With unseen test tongs and extrapolated positions, our method succeeds more often than the other two variants for every tong; given the small number of trials, we regard this as a consistent trend rather than a precise estimate of the gap.
The results for pick position generalization are shown in Fig.~\ref{fig:resvalpos}, and the results for tong generalization are shown in Fig.~\ref{fig:resvaltong}.
Rollouts with the two unseen plates (Fig.~\ref{fig:resplateval}) show qualitatively similar behaviour.
To examine whether the estimated tactile information reflects the differences between the tongs used during training and the unseen test tongs, we visualize the results in Right:Fig.~\ref{fig:tongval}. The horizontal axis represents the measured compliance of each tong, as listed in Table~\ref{tab:tong_properties}, which is obtained by measuring the closing force of the tongs using a force gauge. The vertical axis shows the anticipated tactile force $\hat{z}_f$, averaged over five trials, for a single seen pick-and-place position.
The anticipated force increases with the measured closing force of the tong, including for the three tongs never seen in training. With six tongs this is a trend rather than a calibrated relation, but it indicates that $\hat{z}_f$ carries information about the physical stiffness of the tool.
\subsection{Object Weight Generalization.}
We further evaluate generalization to objects with different weights and shapes in Fig.~\ref{fig:geneobj}, using Test Tong 3. With image-only input the success rate was $0\%$, whereas the full model reached $80\%$.

As the most challenging case, we highlight the result where the robot successfully picked and lifted an unseen object using Test Tong 3. This result is illustrated in Fig.~\ref{fig:objval}.
Figure~\ref{fig:objval} also reports an ablation of the tactile feature set. When the normal force alone is used as the tactile input, the policy applies more force than needed when lifting previously unseen objects; including the shear and slip terms keeps the applied force lower and close to the reference of the training object. This is the feature set used in all other experiments.

\subsection{Performance Comparison with Baseline Methods}
We compare our method with Diffusion Policy (DP)~\cite{chi2023diffusionpolicy} and Feel the Force (FTF)~\cite{feelforce2025}, both trained on the same 55 demonstrations. We report this comparison qualitatively: both methods rarely completed the task in the unseen settings.
DP typically demonstrates strong performance when trained with a large amount of data; however, it does not adapt well to few-data in our setting.
FTF relies heavily on keypoint tracking performance. When the quality of keypoint tracking degrades, the model fails to learn effectively. 
As a result, in tasks like ours—where the tong and object frequently undergo severe occlusions—this approach becomes less suitable.

Taken together, the comparisons indicate that the combination of a keypoint abstraction of the tool and tactile fusion is what allows the policy to transfer across tongs; neither the image-only variant nor the external baselines achieved this with the same data.
\subsection{Extension to Tweezers Task and Multi-Finger Hand}
We further evaluate the proposed method on a more challenging manipulation task using tweezers and multi-finger hand. 
\subsubsection{Application to the Tweezer Task}
The results are shown in Fig.~\ref{fig:pinres}. The definitions of seen and unseen (interpolated and extrapolated) pick positions are identical to those used in the tong experiments shown in Fig.~\ref{fig:posval}.
In the tweezer task, the target objects are significantly smaller, making the manipulation more sensitive to precision. As a result, the image-only setting does not achieve performance comparable to that observed in the tong task. Interestingly, we find that tactile information also plays an effective role in improving performance for such fine-grained manipulation tasks.
The results of the tweezer task are presented in Fig.~\ref{fig:respinfig}.
\subsubsection{Extension to the multi-finger hand}
The generated behaviours using our proposed method are shown in Fig.~\ref{fig:multi}. Trained from eight demonstrations, the multi-finger hand also produced appropriate actions at an unseen pick position. We report this as a qualitative demonstration only; we did not run enough trials for a success rate.

\subsection{Limitations}
\label{subsec:limitations}
The evidence in this paper has three main limitations. First, every success rate rests on a small number of trials per condition (three per tong and pick-and-place position) and a single training seed, so the differences we report are consistent trends, not precise estimates. Second, the keypoint detector is the weakest link of the pipeline: when the gripper occludes the tong tips, or when the heatmap confuses a tip with the object, the relative keypoint features are corrupted; the confidence gate and the anticipated keypoint features $\hat{z}_v$ mitigate but do not remove this failure mode, which we observed most often at pick positions far outside the training distribution. Third, the mapping from gripper opening to tong-tip opening depends on where the tong sits in the gripper, which varied between sessions; the policy inherits this variability from the demonstrations. Finally, the multi-finger and plate-variation results and the comparison with the external baselines are qualitative.

\setlength
\textfloatsep{7.5pt}

\vspace{-3pt}
\section{Conclusion}
\label{sec:conclusion}
\vspace{-3pt}
We presented Force-Aware Keypoint Policies, which combine a keypoint abstraction of the tool with tactile fusion to anticipate the force a tool will transmit and to condition action generation on it. On a real robot trained from 55 demonstrations with three tongs, the method transferred to three unseen tongs and to pick positions outside the training distribution more often than image-only and image+tactile variants, with the caveat that each condition was tested only a few times; two existing baselines, compared qualitatively, rarely completed the task in the unseen settings. The same framework carried over to a tweezers task and, qualitatively, to a multi-fingered hand. Future work will scale the number of trials and tools, replace the single-reference keypoint annotation with learned part discovery, and study how the anticipated force could drive active exploration of a new tool before its first use.
\FloatBarrier
\bibliographystyle{unsrt}
\bibliography{icra2020}%

\end{document}